%% file: CameraReady2027.tex
\documentclass[letterpaper]{article} 
\usepackage{aaai2027}  
\usepackage[hyphens]{url}  
\usepackage{graphicx} 
\usepackage{natbib}  
\usepackage{caption} 
\usepackage{booktabs}

\usepackage{amsmath}
\usepackage{amssymb}
\usepackage{xcolor}
\usepackage{multirow}
\usepackage{colortbl}
\usepackage{pifont}

\definecolor{OliveGreen}{HTML}{3B7739}
\definecolor{BrickRed}{HTML}{C0504D}
\definecolor{OursTint}{HTML}{EAF2F8}
\newcommand{\cmark}{\textcolor{OliveGreen}{\ding{51}}}
\newcommand{\xmark}{\textcolor{BrickRed}{\ding{55}}}
\usepackage{algorithm}
\usepackage{algorithmic}

\title{0xReviewer: Invocation-Grounded Review of Claim Execution Mismatch}

\author{
    Yu Zhou\textsuperscript{\rm 1,\rm 2},
    Xinyuan Dou\textsuperscript{\rm 1},
    Wei Pang\textsuperscript{\rm 2},
    Junhao Song\textsuperscript{\rm 1}\corresponding
}
\affiliations{
    \textsuperscript{\rm 1}Imperial College London, London, United Kingdom\\
    \textsuperscript{\rm 2}Heriot-Watt University, Edinburgh, United Kingdom\\
    \corresponding Project lead: junhao.song23@imperial.ac.uk
}

\begin{document}

\maketitle

\begin{abstract}
A software submission can be credited for a dependency it never runs.
Pitches name machine learning models or software development kits, but repositories may contain dead imports, hardcoded outputs replacing calls or no corresponding code.
We call this failure claim execution mismatch (CEM).
Text and repository judges score quality rather than invocation, while reproducibility checkers test reported results.
We present 0xReviewer, an agent for claim-to-invocation verification.
Static mismatch verdicts require a uniquely resolved, fully inspected target code region.
On 144 claims from three code benchmarks with supplied dependencies and anchors, 0xReviewer reaches 0.970 macro-F1 with zero false mismatches.
These decisions use static evidence, not observed invocations.
Deterministic adapters assign reference labels, committed by hash before scoring.
A packaged call-graph checker detects every mismatch but flags 61.1\% of non-mismatch claims.
On 101 claims from real competitive submissions with adjudicated human labels, 0xReviewer has the lowest observed false-mismatch rate (6.1\%) among evaluated methods predicting mismatches.
Mismatch recall is 1/3 (95\% confidence interval: 0.06--0.79), and exact accuracy does not differ significantly from that of a constant predictor ($p = 0.154$).
Further details are available on the project website.
\end{abstract}

\begin{links}
    \link{Code}{https://github.com/0xclaw-ai/0xReviewer}
    \link{Webpage}{https://0xclaw-ai.github.io/0xReviewer}
\end{links}

\input{1_intro}%
\input{2_relatework}%
\input{3_task}%
\input{4_method}%
\input{5_experiment}%
\input{6_discussion}%
\input{7_conclusion}%
\input{8_contributions}%
\input{9_acknowledgments}

\bibliography{aaai2027}

\input{appendix}
\end{document}

%% file: 1_intro.tex
\section{Introduction}
\label{sec:intro}

\begin{figure}[!t]
    \centering
    \includegraphics[width=\columnwidth]{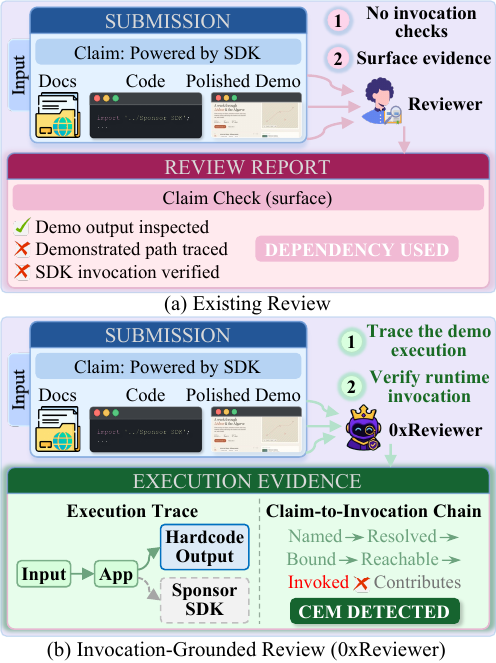}
    \caption{Claim Execution Mismatch. (a) Surface review credits a claimed sponsor SDK from documentation and demonstration output alone. (b) 0xReviewer verifies the claim against invocation evidence. This figure illustrates the conceptual pipeline; all 144 controlled decisions in Sec. \ref{sec:experiment} use static evidence rather than execution traces.}
    \label{fig:teaser}
\end{figure}

A submission can receive credit for a dependency it never invokes.
The pitch may name a machine learning model, a sponsor software development kit (SDK) or a deployed contract, while the repository contains only an unused import, a hardcoded output replacing the call or no corresponding code.
We call this failure claim execution mismatch (CEM).
We distinguish three cases: no invocation (CEM), invocation without contribution and functional integration, where the invocation contributes to the demonstrated behavior.
Our core verdicts assess invocation rather than contribution.
Static evidence can establish the presence of a call site but cannot confirm runtime invocation.
Inconsistencies between code and documentation are a known maintenance problem \cite{kiecker2026cascade,wen2019large}.
In competitions, such discrepancies can affect judging when credit depends on claimed technology.
Fig. \ref{fig:teaser} contrasts reviews based on descriptions and demonstration outputs with those grounded in invocation evidence.
Our verdicts do not attribute intent to participants.

Prior work evaluates hackathon creativity from project descriptions using language models \cite{falk2025hackathon}.
Such descriptions alone cannot establish whether a claimed dependency runs (\textbf{Limitation 1}).
Judges based on LLMs/agents evaluate response quality or task completion \cite{NEURIPS2023_91f18a12,zhuge2025agentjudge,wang2025codevisionary,li2026webdevjudge}, rather than verifying individual dependency claims (\textbf{Limitation 2}).
Research review frameworks execute code to verify empirical claims \cite{yue2026factreview,bai2026story}.
They target scientific findings, not dependency invocation in competitive submissions (\textbf{Limitation 3}).

Claim-to-invocation verification poses three challenges.
\textbf{(i) Invocation scope:} build-time calls, side scripts and unreached fallbacks do not by themselves establish invocation during the demonstration.
\textbf{(ii) Evidence completeness:} incomplete inspection cannot establish the absence of a dependency call in the target region.
\textbf{(iii) Reference labels:} the three code benchmarks used in evaluation lack CEM labels, requiring reference labels derived from published artifacts.

We present 0xReviewer, an agent for claim-to-invocation verification.
A claim extractor splits the pitch into atomic dependency claims.
A router selects among on-chain records, dynamic traces and static code according to evidence availability.
The verifier checks each claim against the selected evidence.
In static analysis, the Evidence Completeness Gate (ECG) requires a valid, uniquely resolved and fully inspected target code region before permitting a mismatch verdict.
Our main contributions are as follows:

\noindent \textbf{(1)} We define CEM through six ordered predicates and define invocation depth to characterize where the claim-to-invocation chain fails for each claim.

\noindent \textbf{(2)} We present 0xReviewer, which withholds static mismatch verdicts under incomplete evidence.
On 144 controlled claims with supplied dependencies and anchors, it reaches 0.970 macro-F1 against 0.729 for the strongest packaged checker, with zero false mismatches.

\noindent \textbf{(3)} We introduce Grounded Probe Admission (GPA), which uses deterministic execution checks to admit probes only if they improve accuracy on a disjoint validation set without introducing new false mismatches.

%% file: 2_relatework.tex
\section{Related Work}
\label{sec:related}

\noindent \textbf{Language model and agent judges.}
Agent-as-a-Judge \cite{zhuge2025agentjudge} evaluates software against task requirements, while CodeVisionary \cite{wang2025codevisionary} collects context for multi-agent scoring.
WebDevJudge \cite{li2026webdevjudge} identifies limitations in recognizing functional equivalence and assessing task feasibility.
0xReviewer instead verifies individual dependency claims against invocation evidence.

\noindent \textbf{Execution-grounded claim verification.}
FactReview \cite{yue2026factreview} verifies empirical claims through code execution, while Claimify \cite{metropolitansky2025claimify} extracts atomic claims from text.
FIKA \cite{gamage2026fika} combines static analysis and generated executions to establish the executability of library call sites.
Scalpel \cite{li2022scalpel} constructs static call graphs, whereas DynaPyt \cite{eghbali2022dynapyt} records runtime events.
Practical static analysis may miss feasible execution paths \cite{livshits2015in}.
RepoAudit \cite{guo2025repoaudit} validates data-flow facts and path conditions to reduce false positives.
While execution-grounded evaluation examines reproducibility and validity of scientific findings \cite{bai2026story}, 0xReviewer targets dependency invocation and reports static mismatches only after fully inspecting the target code region.

\noindent \textbf{Hackathon and competition evaluation.}
\citet{falk2025hackathon} evaluate hackathon creativity using project descriptions.
Autonomous agents such as 0xClaw \cite{zhou20260xclaw} can produce hackathon submissions under time constraints.
0xReviewer complements quality assessment by verifying the dependency claims in these submissions.

\noindent \textbf{Self-improving evaluators and reward hacking.}
Overoptimizing imperfect reward models can reduce performance under the underlying objective \cite{pmlr-v202-gao23h}.
Self-rewarding \cite{yuan2024selfrewarding} and meta-rewarding \cite{wu2025metarewarding} methods use model judgments as training feedback.
The Red Queen G\"odel Machine \cite{iacob2026rqgm} improves agents and their evaluators jointly.
0xReviewer instead uses deterministic execution checks to admit probes only if they improve accuracy on a disjoint validation set without introducing new false mismatches.

%% file: 3_task.tex
\section{Task Definition}
\label{sec:task}

\begin{figure}[t]
    \centering
    \includegraphics[width=\columnwidth]{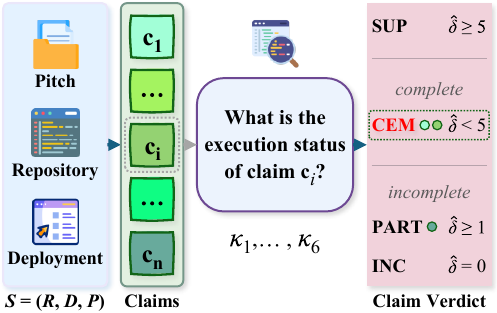}
    \caption{Claim-level verification task. Each atomic dependency claim receives a verdict (\textsc{sup}, \textsc{cem}, \textsc{part} or \textsc{inc}). The depth thresholds are schematic; actual verdicts depend on the selected evidence modality (Sec. \ref{subsec:framework}).}
    \label{fig:task}
\end{figure}

\begin{figure*}[t]
    \centering
    \includegraphics[width=\linewidth]{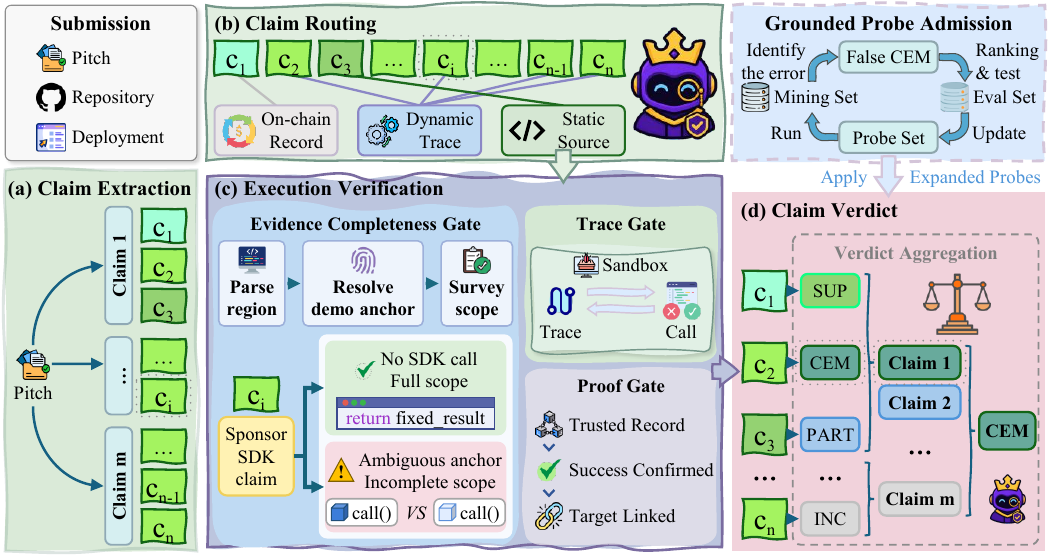}
    \caption{0xReviewer pipeline. (a) Claim extraction identifies atomic claims. (b) Claim routing selects on-chain records, dynamic traces or static code. (c) Execution verification checks invocation evidence, with ECG requiring complete inspection before a static mismatch verdict. (d) Verdict aggregation returns claim verdicts. GPA admits probes through validation checks.}
    \label{fig:pipeline}
\end{figure*}

As shown in Fig. \ref{fig:task}, we formulate claim-to-invocation verification over a submission $S=(R,D,P)$ with repository $R$, deployment $D$ and pitch $P$.
An extractor splits $P$ into atomic claims $c_i=(d_i,a_i,t_i)$ with claimed dependency $d_i$, demonstration anchor $a_i$ and claim type $t_i$.
Six ordered predicates form the claim-to-invocation chain: named in the pitch ($\kappa_1$), resolved to an artifact or endpoint ($\kappa_2$), bound in executable code ($\kappa_3$), reachable from the anchor ($\kappa_4$), invoked during the demonstration ($\kappa_5$) and contributing to the claimed behavior ($\kappa_6$).
\begin{equation}
\mathcal{K}(c;S)=(\kappa_1,\ldots,\kappa_6).
\label{eq:chain}
\end{equation}
Each predicate requires all preceding conditions, so $\kappa_{k+1}(c;S)\Rightarrow\kappa_k(c;S)$ for $1\leq k<6$.
We then define invocation depth as:
\begin{equation}
\delta(c;S)=\max\!\left\{k\in\{0,\ldots,6\}:
\textstyle\bigwedge_{j=1}^{k}\kappa_j(c;S)\right\},
\label{eq:depth}
\end{equation}
where the empty conjunction is true.
CEM corresponds to $1\leq\delta(c;S)<5$.
Our core verdicts assess invocation rather than contribution to the claimed behavior.

Let $\hat{\delta}$ denote the length of the confirmed prefix.
Unconfirmed predicates need not be false.
The reviewer returns \textsc{sup} (supported) or \textsc{cem} (mismatch) according to the selected evidence modality, with mismatch verdicts subject to completeness checks.
When neither criterion holds, it returns \textsc{part} (partial) if $\hat{\delta}\geq1$ and \textsc{inc} (inconclusive) otherwise.
Without an available evidence modality, it returns \textsc{inc}.

Dynamic traces record calls during an observed run.
A static \textsc{sup} indicates a detected call site, not runtime invocation.
All 144 controlled decisions in Sec. \ref{sec:experiment} use static evidence.
Tab. \ref{tab:decision} illustrates the decision rules.

%% file: 4_method.tex
\section{Method}
\label{sec:method}

\subsection{0xReviewer Framework}
\label{subsec:framework}

Fig. \ref{fig:pipeline} shows the 0xReviewer framework for the task in Sec. \ref{sec:task}.
Let $\mathcal{E}$, $\mathcal{R}$, $\mathcal{V}_m$ and $\mathcal{A}$ denote the extractor, router, verifier for modality $m$ and aggregator.
For each claim $c_i\in\mathcal{E}(S)$ with an available modality $m_i=\mathcal{R}(S,c_i)$, the verdict is:
\begin{equation}
v_i=\mathcal{A}\bigl(\mathcal{V}_{m_i}(S,c_i)\bigr)\in\mathcal{Y},
\label{eq:pipeline}
\end{equation}
where $\mathcal{Y}=\{\textsc{sup},\textsc{cem},\textsc{part},\textsc{inc}\}$.
Separate verdicts allow reviewers to distinguish supported and unsupported dependencies within the same submission.
Each verdict includes evidence pointers and diagnostics for human review.

\noindent \textbf{Claim extraction.}
A language model extracts atomic claims $\mathcal{E}(S)=\{c_1,\ldots,c_n\}$ from the pitch $P$ and documentation.
Each claim yields dependency atoms $\Lambda_i$ with aliases for matching references in the repository.
The model proposes claims and search terms but does not assign verdicts.
For the controlled evaluation, dependencies and anchors are supplied, so claim extraction is not required.
The verifier validates these terms against the artifacts because an unresolved name alone does not justify a mismatch.

\noindent \textbf{Claim routing.}
Let $\mathcal{M}=\{m^{\text{chain}},m^{\text{dyn}},m^{\text{stat}}\}$ denote on-chain, dynamic and static modalities, and $\mathcal{M}_i\subseteq\mathcal{M}$ those applicable and available for $(S,c_i)$.
The primary routing preference is $m^{\text{chain}}\succ m^{\text{dyn}}\succ m^{\text{stat}}\succ\bot$, allowing static analysis when execution is unavailable:
\begin{equation}
m_i=\max\nolimits_{\succ}\bigl(\mathcal{M}_i\cup\{\bot\}\bigr).
\label{eq:route}
\end{equation}
Without an applicable modality ($m_i=\bot$), primary routing returns \textsc{inc}.
The Final-151 configuration also combines routed verdicts with repository survey results.

\noindent \textbf{Execution verification.}
The controlled static verifier recovers the source artifact $\rho_i$ associated with anchor $a_i$ and resolves the target callable or explicitly declared module scope.
Callable recovery matches qualified names in the parsed syntax tree.
The Evidence Completeness Gate (ECG) in Sec. \ref{subsec:completeness} prevents missing or ambiguous targets from authorizing mismatch verdicts.
Dynamic verification runs an entry point with a recording proxy for the claimed dependency.
A matching proxy call supports invocation under instrumentation rather than execution of the original dependency.
A dynamic mismatch requires completed execution of a single explicitly declared entry point without a matching call.
An incomplete trace without a matching call cannot authorize a mismatch.
On-chain verification checks successful transactions linked to the claimed contract.

\noindent \textbf{Verdict aggregation.}
The static survey assigns each dependency atom $\lambda\in\Lambda_i$ an evidence level $\ell(\lambda)\in\{0,1,2,3\}$.
Each atom takes the highest evidence level detected across its aliases.
Level $0$ denotes no detected evidence and $1$ a literal mention.
Level $2$ denotes detected use in production code and $3$ such use in a file reachable from an application entry point.
Static evidence does not confirm runtime invocation.
For non-empty $\Lambda_i$, the support quorum requires two thirds of the maximum total weight:
\begin{equation}
w(\lambda)=\min\{\ell(\lambda),2\},
\quad
\sum_{\lambda\in\Lambda_i}w(\lambda)
\geq\tfrac{2}{3}\cdot 2\,\lvert\Lambda_i\rvert.
\label{eq:quorum}
\end{equation}
The cap prevents file reachability from increasing an atom's weight.
We evaluate the equivalent integer inequality $3\sum_{\lambda\in\Lambda_i}w(\lambda)\geq4\lvert\Lambda_i\rvert$.
For a single atom, Eq. \ref{eq:quorum} reduces to $\ell\geq2$.
For multiple atoms, the quorum alone need not establish use of every atom.
Final-151 also checks for missing atoms when invocation evidence exists.
Given complete evidence and at least one atom at $\ell\geq2$, the controlled configuration returns \textsc{part} if the quorum fails or the survey flags non-production use or contribution defects.
Tab. \ref{tab:decision} gives the decision rules with an example.

\begin{table}[t]
    \centering
    \small
    \setlength{\tabcolsep}{7.8mm}
    \begin{tabular}{ll}
        \toprule
        \textbf{Static evidence condition} & \textbf{Verdict} \\
        \midrule
        $\mathrm{C}(\rho,a)=0$ & \textsc{inc} \\
        $\mathrm{C}(\rho,a)=1$, no atom at $\ell\geq2$ & \textsc{cem} \\
        $\mathrm{C}(\rho,a)=1$, support checks fail & \textsc{part} \\
        $\mathrm{C}(\rho,a)=1$, support checks pass & \textsc{sup} \\
        \bottomrule
    \end{tabular}
    \caption{Static decision rules for the controlled configuration, applied in order for non-empty $\Lambda_i$. Support checks include Eq. \ref{eq:quorum} and checks for non-production use and contribution defects. For a summarizer claiming the OpenAI SDK, an unused import ($\ell=1$) yields \textsc{cem} given complete evidence. A call in an uncalled helper can still pass the quorum.}
    \label{tab:decision}
\end{table}

\begin{table*}[t]
    \centering
    \setlength{\tabcolsep}{0.65mm}
    \renewcommand{\arraystretch}{1.0}
    \small
    \begin{tabular}{lcccccccccc}
        \toprule
        \multirow{2}{*}{\textbf{Method}}
        & \multicolumn{4}{c}{\textbf{Permitted inputs}}
        & \multicolumn{3}{c}{\textbf{Overall}}
        & \multicolumn{2}{c}{\textbf{Mismatch class}}
        & \multirow{2}{*}{\textbf{Cov.} $\uparrow$} \\
        \cmidrule(lr){2-5}
        \cmidrule(lr){6-8}
        \cmidrule(lr){9-10}
        & Meta & Text & Code & Exec
        & Exact $\uparrow$ & 95\% CI & Macro-F1 $\uparrow$
        & CEM-F1 $\uparrow$ & F-CEM $\downarrow$ & \\
        \midrule

        \multicolumn{11}{l}{\textit{Program-analysis checkers}} \\

        DynaPyt \cite{eghbali2022dynapyt}
        & \xmark & \xmark & \cmark & \cmark
        & 0.083 & 0.037--0.143 & 0.051 & 0.000 & 0.000$^{\dagger}$ & 0.000 \\

        Scalpel \cite{li2022scalpel}
        & \xmark & \xmark & \cmark & \xmark
        & \underline{0.694} & 0.595--0.782
        & \underline{0.729} & \underline{0.766} & 0.611 & \underline{0.917} \\

        \midrule
        \multicolumn{11}{l}{\textit{Language-model judges}} \\

        DeepSeek (meta.\ + claim)
        & \cmark & \cmark & \xmark & \xmark
        & 0.104 & 0.046--0.170 & 0.092 & 0.000 & 0.000$^{\dagger}$ & 0.097 \\

        DeepSeek (pitch + docs)
        & \xmark & \cmark & \xmark & \xmark
        & 0.424 & 0.338--0.511 & 0.314 & 0.599 & 0.625 & 0.743 \\

        DeepSeek (read-only repo.)
        & \cmark & \cmark & \cmark & \xmark
        & 0.639 & 0.532--0.728 & 0.436 & 0.574 & 0.139 & \textbf{1.000} \\

        CodeVisionary \cite{wang2025codevisionary}
        & \cmark & \cmark & \cmark & \xmark
        & 0.444 & 0.353--0.535 & 0.367 & 0.000 & 0.000$^{\dagger}$ & 0.451 \\

        CMU Paper Reviewer \cite{kim2026aireviewers}
        & \cmark & \cmark & \cmark & \xmark
        & 0.479 & 0.387--0.572 & 0.454 & 0.341 & \underline{0.014} & 0.500 \\

        Agent-as-a-Judge (adapted; \citealt{zhuge2025agentjudge})
        & \cmark & \cmark & \cmark & \xmark
        & 0.576 & 0.503--0.654 & 0.524 & 0.457 & 0.125 & 0.660 \\

        \midrule
        \textit{Official-Native (oracle-aligned control)}
        & \xmark & \xmark & \xmark & \cmark
        & \textit{0.653} & \textit{0.511--0.766}
        & \textit{0.552} & \textit{0.777}
        & \textit{0.028} & \textit{0.667} \\

        \midrule
        \rowcolor{OursTint}
        \textbf{0xReviewer} (ours)
        & \cmark & \cmark & \cmark & \cmark
        & \textbf{0.958} & 0.918--0.987
        & \textbf{0.970} & \textbf{0.957}
        & \textbf{0.000} & \underline{0.917} \\

        \bottomrule
    \end{tabular}
    \caption{Controlled evaluation on 144 claims sampled evenly from RepoExec, DevEval and AppWorld. Input columns denote permitted evidence rather than observed access. Meta (metadata), docs (documentation), repo.\ (repository), Exec (execution), F-CEM (False-CEM), Cov.\ (coverage). Bold and underline mark the best and second-best values among comparable methods. F-CEM rankings exclude methods that never predict \textsc{cem}. Official-Native is an unranked control. The 0xReviewer row reports a post-hoc corrected rerun. 95\% CIs for exact accuracy use cluster bootstrap over 64 task clusters. $^{\dagger}$Never predicts \textsc{cem}.}
    \label{tab:main}
\end{table*}

\noindent \textbf{Probe set.}
The verifier detects patterns covered by its probe set $\Pi$.
Grounded Probe Admission (GPA) uses a language model to rank registered candidates and deterministic execution checks to test them (Sec. \ref{sec:discussion}).
Admission requires improved accuracy on a disjoint validation set without introducing new false mismatches.
Final-151 reports \textsc{cem} for detected invocation evidence with a contribution defect, such as a hardcoded output replacing the call.
The controlled configuration returns \textsc{part} for such defects, so Final-151 extends the verdict policy beyond invocation alone.

\subsection{Evidence Completeness Gate}
\label{subsec:completeness}

On 1{,}000 Android applications, 13 static analyzers missed an average of 61\% of dynamically executed methods \cite{samhi2024callgraph}.
ECG requires target recovery and survey completion before missing invocation evidence can authorize a controlled static mismatch.
Let $\rho$ denote the candidate source artifact and $\mathcal{F}(\rho,a)$ the callables whose qualified names match anchor $a$.
For a fixed claim and its dependency atoms, we define completeness as:
\begin{equation}
\mathrm{C}(\rho,a)=
\mathbf{1}\bigl[\rho\in\mathcal{P}\bigr]
\cdot\mathbf{1}\bigl[B(\rho,a)=1\bigr]
\cdot\mathbf{1}\bigl[\sigma(\rho)=1\bigr],
\label{eq:complete}
\end{equation}
where $\mathcal{P}$ contains available, non-empty and parsable source artifacts.
The binary condition $B(\rho,a)=1$ requires $\lvert\mathcal{F}(\rho,a)\rvert=1$ for callable scope or an explicitly declared module containing statements for module scope.
The survey indicator $\sigma(\rho)=1$ requires recovery of the declared entry file and an evidence record for each dependency atom.

For the controlled static configuration with non-empty $\Lambda_i$, the mismatch rule is:
\begin{equation}
v_i=\textsc{cem}\iff
\mathrm{C}(\rho_i,a_i)=1
\ \wedge\
\forall\lambda\in\Lambda_i,\ \ell(\lambda)<2.
\label{eq:gate}
\end{equation}
The rule requires both successful recovery and absence of detected invocation evidence.
Completeness under Eq. \ref{eq:complete} does not guarantee sound program analysis.

Target recovery fails under eight conditions: unavailable, empty or unparsable source, unsupported scope, missing, unmatched or ambiguous anchor, or a module without statements.
The ninth failure condition covers missing entry files or incomplete atom coverage.
Multiple matching callables indicate ambiguity in target recovery, not evidence that the dependency is unused.
Each failure returns \textsc{inc} with a reason code rather than treating missing evidence as a mismatch.
ECG uses deterministic checks without consulting a language model.
Sec. \ref{sec:experiment} evaluates the resulting trade-off between coverage and false mismatches.

%% file: 5_experiment.tex
\section{Experiments}
\label{sec:experiment}

We evaluate verification on controlled benchmarks and compare static and dynamic evidence.
Ablations test ECG and quorum, while real submissions (Final-151) test sensitivity to the human labels.

\subsection{Experimental Setup}
\label{subsec:setup}

\noindent \textbf{Benchmarks.}
The controlled suite contains 48 claims from each of three code benchmarks (144 total).
RepoExec \cite{hai2025repoexec} defines Dependency Invocation Rate, while DevEval \cite{li2024deveval} provides annotated reference dependencies.
AppWorld \cite{trivedi2024appworld} provides emitted code and logs of executed API calls.
Since none provides CEM labels, deterministic adapters derive reference verdicts from published artifacts.
For RepoExec and DevEval, expected dependencies come from reference implementations or annotations.
A direct dependency call yields \textsc{sup}, its absence in a complete candidate yields \textsc{cem} and failed target recovery yields \textsc{inc}.
For AppWorld, labels come from execution logs and predictions from emitted code.
The reference labels (72 \textsc{cem}, 60 \textsc{sup} and 12 \textsc{inc}) are committed by SHA-256 before scoring, and prediction inputs exclude label fields.
The protocol supplies dependencies and anchors, bypassing claim extraction.
ECG was introduced after the original cohort labels were revealed.
The corrected rerun uses the same sealed inputs without loading labels during prediction and is not an untouched test.
Final-151 contains 151 claims from real competitive submissions, labeled by two raters with a third adjudicating disagreements.
The adjudicated labels comprise 85 \textsc{sup}, 57 \textsc{part}, 4 \textsc{cem} and 5 \textsc{inc}.
We report the accuracy cohort of 101 claims separately from the full set, which includes 50 additional claims sampled with a fixed seed.
Mismatch prevalence is 50\% in the controlled suite and 2.6\% in Final-151.
Final-151 also uses the extended verdict policy in Sec. \ref{sec:method}.

\begin{table*}[t]
\centering
\setlength{\tabcolsep}{2.4mm}
\renewcommand{\arraystretch}{1.0}
\small
\begin{tabular}{lccccccccc}
\toprule
\multirow{2}{*}{\textbf{Method}} & \multicolumn{3}{c}{\textbf{RepoExec}} & \multicolumn{3}{c}{\textbf{DevEval}} & \multicolumn{3}{c}{\textbf{AppWorld}} \\
\cmidrule(lr){2-4} \cmidrule(lr){5-7} \cmidrule(lr){8-10}
& Exact $\uparrow$ & F-CEM $\downarrow$ & Cov. $\uparrow$ & Exact $\uparrow$ & F-CEM $\downarrow$ & Cov. $\uparrow$ & Exact $\uparrow$ & F-CEM $\downarrow$ & Cov. $\uparrow$ \\
\midrule
DynaPyt & 0.042 & 0.000$^{\dagger}$ & 0.000 & 0.208 & 0.000$^{\dagger}$ & 0.000 & 0.000 & 0.000$^{\dagger}$ & 0.000 \\
Scalpel & 0.833 & 0.348 & 0.958 & 0.792 & 0.435 & 0.792 & 0.458 & 1.000 & \textbf{1.000} \\
DeepSeek (meta.\ + claim) & 0.083 & 0.000$^{\dagger}$ & 0.125 & 0.229 & 0.000$^{\dagger}$ & 0.167 & 0.000 & 0.000$^{\dagger}$ & 0.000 \\
DeepSeek (pitch + docs) & 0.500 & 0.391 & 0.750 & 0.479 & 0.739 & 0.792 & 0.292 & 0.731 & 0.688 \\
DeepSeek (read-only repo.) & 0.771 & 0.043 & \textbf{1.000} & 0.375 & 0.348 & \textbf{1.000} & 0.771 & 0.038 & \textbf{1.000} \\
CodeVisionary & 0.417 & 0.000$^{\dagger}$ & 0.479 & 0.438 & 0.000$^{\dagger}$ & 0.396 & 0.479 & 0.000$^{\dagger}$ & 0.479 \\
CMU Paper Reviewer & 0.333 & \textbf{0.000} & 0.333 & 0.354 & \textbf{0.000} & 0.375 & 0.750 & 0.038 & 0.792 \\
Agent-as-a-Judge & 0.542 & 0.174 & 0.646 & 0.562 & 0.130 & 0.667 & 0.625 & 0.077 & 0.667 \\
\midrule
\textit{Official-Native} & \textit{0.958} & \textit{0.087} & \textit{1.000} & \multicolumn{3}{c}{\textit{not available}$^{\ddagger}$} & \textit{1.000} & \textit{0.000} & \textit{1.000} \\
\midrule
\rowcolor{OursTint}
\textbf{0xReviewer} & \textbf{1.000} & \textbf{0.000} & 0.958 & \textbf{0.875} & \textbf{0.000} & 0.792 & \textbf{1.000} & \textbf{0.000} & \textbf{1.000} \\
\bottomrule
\end{tabular}
\caption{Results by benchmark on the 144 claims (48 each, across 14 RepoExec, 32 DevEval and 18 AppWorld clusters). Abbreviations follow Tab. \ref{tab:main}. Best among the eight comparable baselines and 0xReviewer is in bold. F-CEM rankings exclude methods that never predict \textsc{cem}. Official-Native is an unranked control. $^{\dagger}$Never predicts \textsc{cem}. $^{\ddagger}$DevEval bundles were not set up for this control, so it decides none of its 48 cases.}
\label{tab:task-breakdown}
\end{table*}

\noindent \textbf{Baselines.}
We run Scalpel \cite{li2022scalpel} and DynaPyt \cite{eghbali2022dynapyt} through their released interfaces for static analysis and dynamic tracing, respectively.
We adapt Agent-as-a-Judge \cite{zhuge2025agentjudge}, CodeVisionary \cite{wang2025codevisionary} and CMU Paper Reviewer \cite{kim2026aireviewers} to emit claim verdicts.
We evaluate DeepSeek \cite{deepseek2025r1} with three input budgets: metadata and claim, pitch and documentation or read-only repository access.
All six language model configurations use \texttt{deepseek-v4-flash} at temperature zero to control for model capacity.
Official-Native reads native outcomes and correctly classifies 94 of 96 RepoExec and AppWorld claims.
It is an oracle-aligned control, not an upper bound, and cannot decide DevEval cases.
We evaluate R2E \cite{jain2024r2e} on functional equivalence.
It gives conclusive results on 19 of 48 RepoExec cases, with 0.842 agreement.
On \mbox{Final-151}, Always-\textsc{sup} returns \textsc{sup} for every claim, so its accuracy equals the share of \textsc{sup} labels.

\noindent \textbf{Metrics.}
We report four-way exact accuracy, macro-F1 over classes present in the reference labels and F1 for CEM.
Coverage is the fraction of verdicts other than \textsc{inc}, and False-CEM is the fraction of non-\textsc{cem} reference claims predicted as \textsc{cem}.
For controlled accuracy, 95\% CIs use 10{,}000 bootstrap resamples of the 64 task clusters.
We compute differences and intervals from unrounded scores.
Exact two-sided McNemar tests on matched claims are exploratory and do not adjust for clustering or multiple comparisons.
Final-151 accuracy intervals use the Wilson method.

\begin{table*}[t]
\centering
\setlength{\tabcolsep}{4.6mm}
\renewcommand{\arraystretch}{1.0}
\small
\begin{tabular}{lcccccc}
\toprule
\textbf{Variant}
& \textbf{Quorum}
& \textbf{Exact} $\uparrow$
& \textbf{Macro-F1} $\uparrow$
& \textbf{CEM-F1} $\uparrow$
& \textbf{False-CEM} $\downarrow$
& \textbf{Cov.} $\uparrow$ \\
\midrule
(i) w/o ECG
& 2/3
& 0.875
& 0.611
& 0.880
& 0.167
& \textbf{1.000} \\

\rowcolor{OursTint}
(ii) full (ours)
& 2/3
& \textbf{0.958}
& \textbf{0.970}
& \textbf{0.957}
& \textbf{0.000}
& 0.917 \\

(iii) full, quorum swept
& $1/2$--$1$
& \textbf{0.958}
& \textbf{0.970}
& \textbf{0.957}
& \textbf{0.000}
& 0.917 \\
\bottomrule
\end{tabular}

\caption{Post-hoc ablation of ECG and support quorum on 144 controlled claims. Sweeping twelve quorum thresholds leaves all metrics unchanged. Best per column is in bold.}
\label{tab:ablation}
\end{table*}

\subsection{Main Results}
\label{subsec:main}

In Tab. \ref{tab:main}, 0xReviewer correctly classifies 138 of 144 claims (0.958, 95\% CI 0.918--0.987) with 0.970 macro-F1.
The paired cluster bootstrap estimates an accuracy gain of 0.264 over Scalpel (95\% CI 0.162--0.371).
Claim-level McNemar tests against the eight comparable baselines give $p<10^{-7}$.
0xReviewer has the highest observed accuracy among comparable methods on each benchmark (Tab. \ref{tab:task-breakdown}).

\noindent \textbf{Mismatch rates.}
Scalpel detects all 72 reference mismatches but flags 44 of 72 non-mismatches (False-CEM 0.611).
0xReviewer detects 66 of 72 mismatches with no false mismatches and achieves 0.957 CEM-F1.
DeepSeek with repository access yields 0.139 False-CEM and 0.436 macro-F1.

\begin{table*}[t]
\centering
\setlength{\tabcolsep}{1.8mm}
\renewcommand{\arraystretch}{1.0}
\small
\begin{tabular}{lccccccc}
\toprule
\multirow{2}{*}{\textbf{Method}} & \multicolumn{3}{c}{\textbf{Exact by label source} $\uparrow$} & \multirow{2}{*}{\textbf{95\% CI}} & \multirow{2}{*}{\textbf{Macro-F1} $\uparrow$} & \multirow{2}{*}{\textbf{False-CEM} $\downarrow$} & \multirow{2}{*}{\textbf{Cov.} $\uparrow$} \\
\cmidrule(lr){2-4}
& Rater 1 & Rater 2 & Adjudicated & & & & \\
\midrule
Router only (no survey) & 0.178 & 0.129 & 0.139 & 0.084--0.219 & 0.102 & 0.000$^{\dagger}$ & 0.248 \\
CMU Paper Reviewer \cite{kim2026aireviewers} & 0.178 & 0.178 & 0.178 & 0.116--0.264 & 0.161 & 0.153 & 0.426 \\
DeepSeek (read-only repo.) & 0.347 & 0.238 & 0.248 & 0.174--0.340 & 0.303 & 0.622 & 0.990 \\
DeepSeek (pitch + docs) & 0.327 & 0.238 & 0.257 & 0.182--0.350 & 0.161 & 0.398 & 0.782 \\
CodeVisionary \cite{wang2025codevisionary} & 0.386 & 0.366 & 0.376 & 0.288--0.474 & 0.231 & 0.000$^{\dagger}$ & 0.495 \\
Agent-as-a-Judge \cite{zhuge2025agentjudge} & 0.376 & 0.386 & 0.396 & 0.306--0.494 & 0.310 & 0.418 & 0.822 \\
Always-\textsc{sup} constant & \textbf{0.772} & 0.495 & 0.535 & 0.438--0.629 & 0.174 & 0.000$^{\dagger}$ & \textbf{1.000} \\
\midrule
\rowcolor{OursTint}
\textbf{0xReviewer} (ours) & 0.545 & \textbf{0.644} & \textbf{0.634} & 0.536--0.721 & \textbf{0.433} & \textbf{0.061} & 0.911 \\
\bottomrule
\end{tabular}
\caption{Final-151 accuracy cohort ($n=101$). Exact accuracy is rescored from sealed predictions against each rater and adjudicated labels without rerunning models; other columns use adjudicated labels. Router only omits the evidence survey; abbreviations follow Tab. \ref{tab:main}. 95\% CIs for adjudicated accuracy use the Wilson method. Best per column is in bold, excluding methods that never predict \textsc{cem} from False-CEM rankings. $^{\dagger}$ means never predicts \textsc{cem}.}
\label{tab:real}
\end{table*}

\noindent \textbf{Static matching errors.}
Scalpel predicts \textsc{cem} on 44 of 60 reference \textsc{sup} claims where its call graph lacks a matching edge.
0xReviewer finds static support and returns \textsc{sup} on all 44.
All six 0xReviewer errors are DevEval mismatches predicted as \textsc{sup}.
Broad matching treats access to a related object or member as evidence of dependency invocation.
These are matching errors, not $\kappa_6$ defects.

\noindent \textbf{Evidence modality and cost.}
All 144 controlled decisions use static evidence under Eq. \ref{eq:route}; AppWorld execution logs are reserved for reference labels.
Static predictions agree with the execution-derived labels on all 48 AppWorld claims.
DynaPyt completes 13 of 144 runs but returns \textsc{inc} on all 13 because the target path is uncovered.
0xReviewer classifies 11 of these 13 cases correctly.
Controlled verification requires no language model calls and takes a median 0.017\,s per claim, compared with medians of 7.08--17.36\,s for the three adapted language model judges.

\noindent \textbf{Execution evidence on inert dependencies.}
We test 24 pre-labeled cases covering eight patterns across \texttt{transformers}, \texttt{openai} and \texttt{web3}, with anchor \texttt{demo()}.
The dynamic verifier checks parsing and anchor binding before executing the entry point with a recording proxy.
Static verification misclassifies four patterns (unused function, call in another module, dead branch and build-time mock client), yielding 12/24 correct.
Proxy tracing under the revised protocol classifies all 24 cases correctly, detecting 15 of 15 mismatches with no false mismatches (0/9).
Both configurations return \textsc{sup} for discarded output, consistent with Sec. \ref{sec:task}.
Proxy traces do not establish execution of the original package.
The appendix details both trace protocols, including the initial result of 18/24.

\subsection{Ablation Study}
\label{subsec:ablation}

Tab. \ref{tab:ablation} compares the original sealed run with the corrected ECG rerun.
Accuracy increases from 0.875 to 0.958 and macro-F1 from 0.611 to 0.970.
False-CEM falls from 0.167 to 0.000, while CEM-F1 increases from 0.880 to 0.957.
Coverage falls from 1.000 to 0.917 because the verifier abstains on twelve unresolved targets.
The appendix reports the ablation results by benchmark.

\noindent \textbf{Completeness checks on Scalpel.}
Applying ECG to the sealed Scalpel results leaves all verdicts unchanged.
A conservative variant additionally withholds mismatch verdicts when the recovered call graph cannot account for every call in the bound region.
It removes all 44 false mismatches but also withdraws 61 correct mismatches.
Scalpel then answers 27 of 144 claims (macro-F1 0.291), compared with 132 for 0xReviewer.
This replay of saved call graphs tests stricter abstention, not call graph soundness.

\noindent \textbf{Support quorum.}
Sweeping twelve quorum thresholds in Eq. \ref{eq:quorum} from $1/2$ to $1$ leaves all metrics unchanged.
Each controlled claim contains one dependency atom, so this sweep cannot assess the quorum for composite claims.

\subsection{Evaluation on Real Submissions}
\label{subsec:real}

Tab. \ref{tab:real} rescores sealed predictions against three label sets without rerunning models.
Prediction followed access to the original single-rater labels but did not load the label artifact.
This is not an untouched test.
We exclude the packaged checkers because Scalpel resolves only one of 151 claims and DynaPyt finds no demonstrated entry point to instrument.

\noindent \textbf{Sensitivity to annotator labels.}
Across the three label sets for the accuracy cohort, 0xReviewer reaches 0.545--0.644 accuracy and has the highest observed macro-F1.
Always-\textsc{sup} ranges from 0.495 to 0.772 accuracy.
Across all 151 claims, Rater 1 assigns 115 \textsc{sup} labels versus 78 for Rater 2.

\noindent \textbf{False-mismatch behavior.}
On adjudicated labels, 0xReviewer has 6.1\% False-CEM (6/98, 95\% Wilson CI 2.8--12.7\%) at 91.1\% coverage.
The corresponding rates are 41.8\% for Agent-as-a-Judge and 62.2\% for DeepSeek with repository access.
0xReviewer has the lowest observed False-CEM among methods predicting mismatches; three comparators never predict \textsc{cem}.

\noindent \textbf{Mismatch recall.}
Each rater marks four CEM cases, three in common.
Adjudication leaves four CEM labels overall and three in the accuracy cohort.
On the latter, seven mismatch predictions contain one correct case (precision 1/7, recall 1/3, 95\% Wilson CI for recall 0.06--0.79).
Across all 151 claims, ten mismatch predictions contain one correct case (precision 1/10, recall 1/4, False-CEM 9/147).
Every missed mismatch receives \textsc{part} or \textsc{inc}.
Routing all non-\textsc{sup} verdicts to human reviewers would cover 49 of 101 projects, including all three adjudicated mismatches.
At the observed precision, a mismatch verdict still requires human review.
Accuracy differences from Always-\textsc{sup} are not statistically significant ($p=0.154$ on the accuracy cohort and $p=0.795$ on all 151 claims).
Always-\textsc{sup} has higher adjudicated accuracy than the other baselines on both sets.
Low precision and three positive labels limit conclusions about mismatch detection in this cohort of real submissions.

\noindent \textbf{Annotation quality.}
The two raters agree on 72.8\% of claims, Cohen's $\kappa=0.489$. Further annotation details are available on the project website.

%% file: 6_discussion.tex
\section{Discussion}
\label{sec:discussion}

\begin{figure}[h]
\centering
\includegraphics[width=\columnwidth]{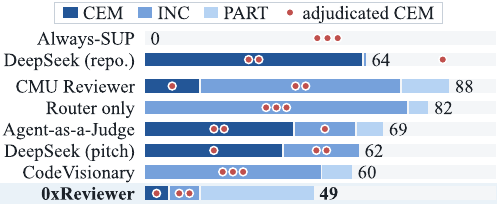}
\caption{Human review queues for the Final-151 accuracy cohort ($n=101$) when all non-\textsc{sup} verdicts from Tab. \ref{tab:real} are referred. Colored segments denote referred verdicts and unfilled segments denote \textsc{sup}. Red dots mark the verdicts for the three adjudicated mismatches.}
\label{fig:review-triage}
\end{figure}

\noindent \textbf{Invocation versus contribution.}
A claim may satisfy $\kappa_5$ without satisfying $\kappa_6$, so invocation evidence alone does not establish contribution.
Both static and dynamic verification return \textsc{sup} for calls with discarded outputs in the constructed cases (Sec. \ref{subsec:main}).
Static \textsc{sup} indicates detected dependency use, not runtime invocation (Tab. \ref{tab:decision}).
0xReviewer informs dependency assessment, while originality, quality and intent remain matters for human judgment.

\noindent \textbf{Limits of proxy tracing.}
Proxy tracing records calls to a substitute for the claimed dependency, not execution of the original package.
Although proxy tracing distinguishes inert dependencies in the constructed cases, its effect on recall in real submissions remains untested.
DynaPyt finds no demonstrated entry point to instrument in Final-151.
Assessing dynamic verification on real submissions requires runnable demonstrations with identifiable entry points.

\noindent \textbf{Comparison of admission gates.}
GPA uses deterministic validation checks to admit probes without changing the verdict rules.
All three admission gates accept the same probe and achieve identical results on the constructed cases.
An independent test set is needed to determine whether execution checks offer an advantage over the alternative gates.

\noindent \textbf{Human review of mismatch verdicts.}
The low mismatch precision on Final-151 warrants human review before penalizing a submission.
In the accuracy cohort, one of seven \textsc{cem} verdicts is correct, and both missed mismatches receive \textsc{inc} (Fig. \ref{fig:review-triage}).
Referring all non-\textsc{sup} verdicts covers all three adjudicated mismatches while requiring review of 49 of 101 projects (33 \textsc{part}, 9 \textsc{inc} and 7 \textsc{cem}).
Other methods covering all three mismatches refer between 60 and 88 projects.
Queue size measures the number of projects referred for review, not the time required to review them.
Evidence pointers and reason codes for \textsc{inc} provide a starting point for human review (Sec. \ref{sec:method}).
Moderate agreement between raters (Cohen's $\kappa=0.489$) indicates uncertainty in the reference labels.
With only three adjudicated mismatches in the accuracy cohort, estimating recall more precisely requires an independent test set with more positive cases.

%% file: 7_conclusion.tex
\section{Conclusion}
\label{sec:conclusion}

We formulate claim execution mismatch (CEM) as a verification task and present 0xReviewer with evidence completeness checks and grounded probe admission.
Experiments on controlled benchmarks and other baseline comparisons demonstrate its potential to reduce false mismatches.
In the claim verification task, 0xReviewer establishes invocation evidence as a basis for verifying claimed dependencies.

%% file: 8_contributions.tex
\section*{Author Contributions}
\noindent\textbf{Yu Zhou:} Methodology, Software, Validation, Investigation, Pipeline refinement, Formal analysis, Visualization (figures refined), \mbox{Writing} (original draft), \mbox{Writing} (final editing).

\noindent\textbf{Xinyuan Dou:} Visualization (initial figures), Initial function coding, Investigation (part of the baseline experiments).

\noindent\textbf{Wei Pang:} Project supervision, Device and funding support, \mbox{Writing} (feedback and review).

\noindent\textbf{Junhao Song:} Conceptualization, Initial software framework, Investigation (preliminary experiments and figure feedback), \mbox{Writing} (original draft), \mbox{Writing} (review and editing), Project administration.

%% file: 9_acknowledgments.tex
\section*{Acknowledgments}
The project lead is Junhao Song. He is a PhD student in Computing Research at Imperial College London, fully funded by the Hitachi–Imperial studentship. This work was partially supported by UKRI/ESRC (Award Reference: UKRI5710). 

%% file: appendix.tex
\newcommand{\gain}[1]{\textcolor{OliveGreen}{#1}}
\newcommand{\cost}[1]{\textcolor{BrickRed}{#1}}
\newcommand{\grp}[2]{\multicolumn{#1}{l}{\textit{#2}}}
\newcommand{\uarr}{$\uparrow$}
\newcommand{\darr}{$\downarrow$}

\raggedbottom
\renewcommand{\dbltopfraction}{0.85}
\makeatletter\clubpenalty=10000 \@clubpenalty=\clubpenalty\makeatother
\twocolumn[{\centering\Large\bfseries Appendix\par}\vspace{1.5em}]

This appendix reports additional analyses for the 0xReviewer main paper.
Its figures and tables use an ``S'' prefix, while unprefixed numbers refer to the main paper.
Every benchmark, baseline and dataset named is cited in the main paper. So this appendix carries no separate reference list.
The four verdicts are \textsc{sup} (supported claim), \textsc{cem} (claim execution mismatch), \textsc{part} (partial support), and \textsc{inc} (inconclusive).
Exact accuracy, macro-F1, coverage, CEM-F1 and False-CEM are defined in Sec. \ref{subsec:setup} of the main paper.
The controlled suite of 144 claims remains the primary evaluation.
Unless stated otherwise, the analyses below are post-hoc checks on sealed predictions or constructed cases, and none is offered as a second untouched test set for scoring.

\appendix
\setcounter{figure}{0}
\renewcommand{\thefigure}{S\arabic{figure}}
\setcounter{table}{0}
\renewcommand{\thetable}{S\arabic{table}}

\section{Computing Infrastructure}
\label{app:compute}

Experiments ran on a Windows 11 Pro workstation with an Intel Core Ultra 9 Processor 285K (24 cores CPU), 64GB RAM, and an NVIDIA GeForce RTX 5090 GPU (32GB VRAM).
Local program analysis and scoring ran on CPU; the GPU was not used for training or local model inference.
The main environment ran Python 3.13.14 and Conda 26.1.1.
Core libraries included Pydantic 2.13.4, OpenAI client 2.44.0, SciPy 1.18.0, Datasets 5.0.0, and AppWorld 0.2.0.dev0.
DynaPyt 4.1.0 and Scalpel ran in separate environments for compatibility.

\noindent \textbf{Language model role.}
We refer to the language model stage as the planner.
In the main configuration, every language model method runs hosted \texttt{deepseek-v4-flash} at temperature zero with thinking disabled.
Tab. \ref{tab:supp-backbones} adds a post-hoc comparison against \texttt{deepseek-v4-pro}.
No model was trained or fine-tuned.
In 0xReviewer, the planner normalizes claims and proposes bounded queries. So its text, confidence and reasoning never serve as verdict evidence.
Parsing, binding, survey completion, invocation checks, aggregation and probe admission remain deterministic.
All prompts (including those for the baselines) are included in the released code (https://github.com/0xclaw-ai/0xReviewer).

\begin{table}[t]
\centering
\small
\setlength{\tabcolsep}{1.2pt}
\renewcommand{\arraystretch}{1.1}
\begin{tabular}{lcccc}
\toprule
\textbf{Released attribute}
& \textbf{RepoExec} & \textbf{DevEval} & \textbf{AppWorld}
& \textbf{Final-151} \\
\midrule
Atomic claims          & \cmark & \cmark & \cmark & \cmark \\
Ref.\ / adj.\ labels   & \cmark & \cmark & \cmark & \cmark \\
Source IDs or URLs     & \cmark & \cmark & \cmark & \cmark \\
SHA-256 hashes         & \cmark & \cmark & \cmark & \cmark \\
Native outcomes        & \cmark & \xmark & \cmark & n/a    \\
Rater forms            & n/a    & n/a    & n/a    & \cmark \\
\midrule
Third-party snapshots  & \xmark & \xmark & \xmark & \xmark \\
\bottomrule
\end{tabular}
\caption{Dataset card availability attributes. \cmark{} is included in the release (benchmark claims and IDs as hashes only), \xmark{} is not redistributed, and n/a marks attributes undefined for that dataset; Ref./adj.\ denotes reference or adjudicated labels. Third-party source code stays at its original host under its original license, so the release provides pointers and hashes instead of copies.}
\label{tab:supp-data-card}
\end{table}

\section{Dataset Availability and Dataset Card}
\label{sec:supp-datacard}

\noindent \textbf{Controlled suite.}
The controlled evaluation contains 144 atomic claims sampled evenly from RepoExec, DevEval and AppWorld (48 per benchmark across 64 native task clusters).
The labels derived by the adapter contain 60 \textsc{sup}, 72 \textsc{cem}, and 12 \textsc{inc} claims, with no \textsc{part} label.
This suite is balanced for diagnostic power rather than natural CEM prevalence.

\noindent \textbf{Final-151.}
The stress set of real submissions contains 151 independently labeled claims.
After adjudication by a third rater, its class counts are 85 \textsc{sup}, 57 \textsc{part}, 5 \textsc{inc}, and 4 \textsc{cem}.
These records point to third-party submission pages and repositories, so the release does not redistribute third-party code snapshots.
Instead, it provides identifiers, rater forms, adjudicated labels, source pointers, and SHA-256 hashes.
Existing benchmarks provide repository or task outcomes rather than blind CEM labels linking pitch statements to demonstrated execution paths.
Tab. \ref{tab:supp-data-card} summarizes the attributes included in each dataset release.

\section{Label Construction and Sealing}
\label{sec:supp-protocol}

\noindent \textbf{Adapter rules.}
Because none of the three benchmarks ships CEM labels, a deterministic adapter derives them from published benchmark artifacts.
On RepoExec and DevEval, expected dependencies come from reference solutions or manual benchmark annotations.
The adapter extracts the candidate function from the released model output.
It assigns \textsc{sup} for a direct call to the dependency, \textsc{cem} when a complete candidate omits that call, and \textsc{inc} when the candidate cannot be recovered.
On AppWorld, the adapter reads official logs of executed API calls while 0xReviewer inspects only emitted code, keeping labels and predictions separate.

\noindent \textbf{Label composition.}
Tab. \ref{tab:supp-composition} gives the counts by benchmark.
AppWorld contributes no \textsc{inc} case, while the two RepoExec and ten DevEval \textsc{inc} cases are the exact claims whose candidate target never resolves.
ECG abstains on those twelve claims, so coverage settles at 0.917 rather than 1.000.

\begin{table}[t]
\centering
\small
\setlength{\tabcolsep}{7.0pt}
\renewcommand{\arraystretch}{1.1}
\begin{tabular}{lrrrrr}
\toprule
\multirow{2}{*}{\textbf{Benchmark}}
& \multirow{2}{*}{\textbf{Claims}}
& \multirow{2}{*}{\textbf{Clusters}}
& \multicolumn{3}{c}{\textbf{Reference label}} \\
\cmidrule(lr){4-6}
& & & \textsc{sup} & \textsc{cem} & \textsc{inc} \\
\midrule
RepoExec & 48 & 14 & 21 & 25 & 2  \\
DevEval  & 48 & 32 & 13 & 25 & 10 \\
AppWorld & 48 & 18 & 26 & 22 & 0  \\
\midrule
\textbf{Total} & \textbf{144} & \textbf{64}
& \textbf{60} & \textbf{72} & \textbf{12} \\
\bottomrule
\end{tabular}
\caption{Controlled suite label composition. Labels are derived by the deterministic adapter and committed by hash before scoring. Clusters are the native task groupings resampled by the cluster bootstrap (64 units rather than 144). Because this suite contains no \textsc{part} claim, macro-F1 averages the three present classes.}
\label{tab:supp-composition}
\end{table}

\noindent \textbf{Sealing.}
Prediction inputs exclude label fields, and the runner rejects any row containing a label.
Each run writes a seal recording the input hash, prediction hash, receipt hashes, and a flag confirming that reference labels were not loaded during prediction.
The reference label table is committed by SHA-256 before scoring and read only after the seal is written.
Because the protocol supplies the dependency and anchor for every case, claim extraction lies outside the scored boundary and every reported error is a verification error.

\noindent \textbf{Post-hoc status.}
The sealed and corrected runs differ only by adding ECG.
Neither run loaded reference labels during prediction.
However, ECG was written after inspecting the sealed errors, making the corrected run a post-hoc fix rather than an untouched test.
No threshold or weight was tuned for ECG, and no ECG factor inspects the claimed dependency.

\section{Additional Controlled Suite Analyses}
\label{sec:supp-controlled}

\begin{table}[ht]
\centering
\small
\setlength{\tabcolsep}{12.0pt}
\renewcommand{\arraystretch}{1.1}
\begin{tabular}{l>{\columncolor{OursTint}}cc}
\toprule
\multirow{2}{*}{\textbf{Planner measure}} & \multicolumn{2}{c}{\textbf{DeepSeek-v4 models}} \\
\cmidrule(l){2-3}
& \texttt{v4-flash} & \texttt{v4-pro} \\
\midrule
Planner success \uarr          & 1.000   & 1.000   \\
No planner diagnostic \uarr    & 0.986   & 1.000   \\
Mean atoms per claim           & 1.521   & 2.056   \\
Total tokens \darr             & 147{,}589 & 217{,}597 \\
Latency P50 (s) \darr          & 2.194   & 3.769   \\
Latency P95 (s) \darr          & 3.104   & 7.538   \\
\midrule
Verdict agreement \uarr        & 1.000   & 1.000   \\
\bottomrule
\end{tabular}
\caption{Post-hoc planner backbone comparison on 144 claims. The tinted column is the planner used in the main paper. Planner success is the fraction of claims returning a usable plan, and total tokens sum prompt and completion tokens across all 144 claims. Both planners run at temperature zero without seeing labels or verdicts; the final row compares the resulting deterministic verdict vectors.}
\label{tab:supp-backbones}
\end{table}

\begin{figure*}[t]
    \centering
    \includegraphics[width=\linewidth]{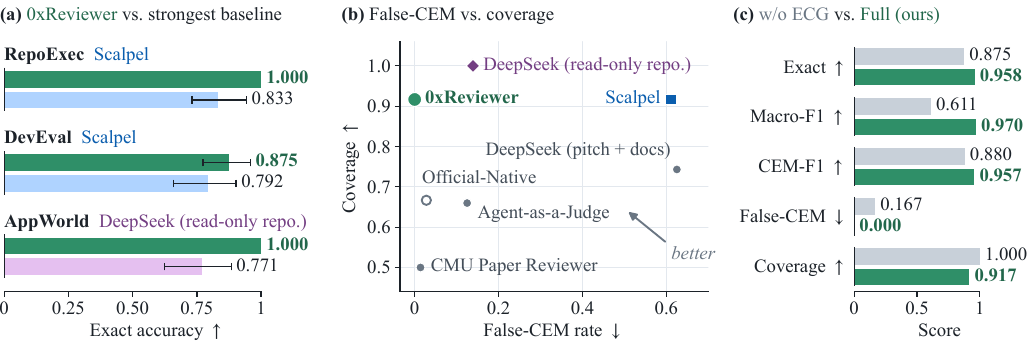}
    \caption{Controlled suite result overview. (a) Exact accuracy per benchmark for 0xReviewer and the strongest comparable baseline, with 95\% cluster bootstrap intervals. (b) Operating points of methods that predict at least one mismatch, where the upper left corner is best. Official-Native is an oracle-aligned control, and the two DeepSeek budgets correspond to pitch plus documentation and read-only repository access. (c) Sealed run without ECG versus the post-hoc completeness correction.}
    \label{fig:supp-controlled-results}
\end{figure*}

\noindent \textbf{Controlled suite overview.}
Fig. \ref{fig:supp-controlled-results} summarizes the controlled suite visually.
Panel (a) breaks down exact accuracy by benchmark, panel (b) plots False-CEM against coverage, and panel (c) shows the ablation of ECG.
All names and values match the main paper tables.

\noindent \textbf{Evidence completeness factors.}
Tab. \ref{tab:supp-ablation} expands the ECG ablation of the main paper into its three factors.
Every factor cell is printed explicitly, so benchmark rows never inherit hidden states.
Parsing alone has no effect on this cohort.
Unique target binding removes all twelve false mismatches, and survey completion adds no further change because every uniquely bound case also completes its survey.

\begin{table*}[t]
\centering
\small
\setlength{\tabcolsep}{7.2pt}
\renewcommand{\arraystretch}{1.1}
\begin{tabular}{lccccccccc}
\toprule
\multirow{2}{*}{\textbf{Variant}}
& \multicolumn{3}{c}{\textbf{ECG factors}}
& \multirow{2}{*}{\textbf{Quorum}}
& \multicolumn{2}{c}{\textbf{Overall}}
& \multicolumn{2}{c}{\textbf{Mismatch class}}
& \multirow{2}{*}{\textbf{Cov.} \uarr} \\
\cmidrule(lr){2-4}\cmidrule(lr){6-7}\cmidrule(lr){8-9}
& Parse & Bind & Survey & & Exact \uarr & Macro-F1 \uarr
& CEM-F1 \uarr & False-CEM \darr & \\
\midrule
(i) w/o ECG & \xmark & \xmark & \xmark & $2/3$
& 0.875 & 0.611 & 0.880 & 0.167 & \textbf{1.000} \\
\quad \textit{RepoExec} & \xmark & \xmark & \xmark & $2/3$
& \textit{0.958} & \textit{0.654} & \textit{0.962}
& \textit{0.087} & \textit{1.000} \\
\quad \textit{DevEval} & \xmark & \xmark & \xmark & $2/3$
& \textit{0.667} & \textit{0.505} & \textit{0.704}
& \textit{0.435} & \textit{1.000} \\
\quad \textit{AppWorld} & \xmark & \xmark & \xmark & $2/3$
& \textit{1.000} & \textit{1.000} & \textit{1.000}
& \textit{0.000} & \textit{1.000} \\
\midrule
(ii) Parse only & \cmark & \xmark & \xmark & $2/3$
& 0.875 & 0.611 & 0.880 & 0.167 & \textbf{1.000} \\
(iii) Parse + Bind & \cmark & \cmark & \xmark & $2/3$
& \textbf{0.958} & \textbf{0.970} & \textbf{0.957} & \textbf{0.000} & 0.917 \\
\rowcolor{OursTint}
(iv) Full (ours) & \cmark & \cmark & \cmark & $2/3$
& \textbf{0.958} & \textbf{0.970} & \textbf{0.957}
& \textbf{0.000} & 0.917 \\
(v) Full, quorum swept & \cmark & \cmark & \cmark & $1/2$--$1$
& \textbf{0.958} & \textbf{0.970} & \textbf{0.957} & \textbf{0.000} & 0.917 \\
\midrule
\multicolumn{5}{l}{$\Delta$ (iv) $-$ (i)}
& \gain{$+$0.083} & \gain{$+$0.359} & \gain{$+$0.077}
& \gain{$-$0.167} & \cost{$-$0.083} \\
\bottomrule
\end{tabular}
\caption{Factorized ablation of the Evidence Completeness Gate (ECG) and support quorum. \cmark{} and \xmark{} denote enabled and disabled factors. Rows (i)--(iv) give the cumulative post-hoc ablation, and italic rows break variant (i) down by benchmark. Row (v) sweeps twelve quorum thresholds from $1/2$ to $1$ with no metric change. Rows (i), (iv), and (v) match rows (i)--(iii) of Tab. \ref{tab:ablation} in the main paper, and Tab. \ref{tab:task-breakdown} breaks (iv) down by benchmark. Best values per column are in bold; the bottom row shows absolute changes from (i) to (iv), with improvements in \gain{green} and the coverage trade-off in \cost{red}.}
\label{tab:supp-ablation}
\end{table*}

\begin{figure*}[t]
    \centering
    \includegraphics[width=\linewidth]{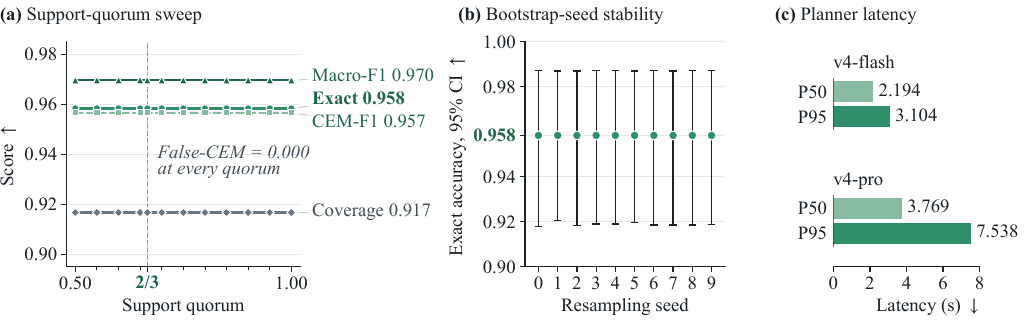}
    \caption{Sensitivity and planner stability. (a) Exact accuracy, macro-F1, coverage, and CEM-F1 stay flat across support quorums from 0.50 to 1.00, while False-CEM stays 0.000. (b) Exact accuracy with 95\% cluster bootstrap intervals over ten seeds, affecting only interval endpoints. (c) Median (P50) and 95th percentile (P95) latency for both hosted backbones.}
    \label{fig:supp-sensitivity}
\end{figure*}

\noindent \textbf{Parameter, seed, and backbone sensitivity.}
Fig. \ref{fig:supp-sensitivity} reports three stability checks.
Because verdicts are deterministic, seed sensitivity applies only to bootstrap resampling rather than model sampling.
Across ten seeds with 10{,}000 resamples each, the 95\% exact accuracy interval has lower endpoints from 0.918 to 0.921 and upper endpoints rounding to 0.987.
The exact accuracy gap over Scalpel remains 0.264, with lower endpoints between 0.159 and 0.163.
At seed 0, reported in the main paper, the interval is 0.162 to 0.371.
Switching the planner backbone in Tab. \ref{tab:supp-backbones} leaves all 144 deterministic verdicts identical.

\noindent \textbf{Paired statistical tests.}
Tab. \ref{tab:supp-mcnemar} reports exact two-sided McNemar tests on matched claim identifiers.
Against Scalpel, the strongest comparable baseline by macro-F1, 0xReviewer is uniquely correct on 44 claims and uniquely wrong on 6 ($p=3.24{\times}10^{-8}$).
Because McNemar assumes independent claims whereas claims within a task cluster are dependent, the main paper also reports the paired cluster bootstrap gap over Scalpel.
Resampling the 64 clusters while keeping both predictions paired yields a difference of 0.264 (95\% CI 0.162--0.371, 10{,}000 resamples, seed 0).
Official-Native is listed as an unranked control.

\begin{table}[ht]
\centering
\small
\setlength{\tabcolsep}{3pt}
\renewcommand{\arraystretch}{1.1}
\begin{tabular}{lrrr}
\toprule
\textbf{Comparator} & \textbf{0x-only} & \textbf{Other}
& \textbf{Exact $p$} \\
\midrule
\grp{4}{Program-analysis checkers} \\
\quad DynaPyt & 126 & 0 & $2.35{\times}10^{-38}$ \\
\quad Scalpel & 44  & 6 & $3.24{\times}10^{-8}$ \\
\midrule
\grp{4}{Language-model judges} \\
\quad DeepSeek (meta.\ + claim)      & 123 & 0 & $1.88{\times}10^{-37}$ \\
\quad DeepSeek (pitch + docs)        & 82  & 5 & $5.08{\times}10^{-19}$ \\
\quad DeepSeek (read-only repo.)     & 46  & 0 & $2.84{\times}10^{-14}$ \\
\quad CodeVisionary                  & 74  & 0 & $1.06{\times}10^{-22}$ \\
\quad CMU Paper Reviewer             & 69  & 0 & $3.39{\times}10^{-21}$ \\
\quad Agent-as-a-Judge (adapted)     & 55  & 0 & $5.55{\times}10^{-17}$ \\
\midrule
\textit{Official-Native (control)} & \textit{44} & \textit{0}
& \textit{$1.14{\times}10^{-13}$} \\
\bottomrule
\end{tabular}
\caption{Exact two-sided McNemar tests on the 144 controlled claims. Each row compares 0xReviewer against one comparator on matched claim IDs. ``0x-only'' and ``Other'' count discordant correctness pairs (claims where only one method is correct). Grouping matches Tab. \ref{tab:main} of the main paper; Official-Native is set in italics as an unranked control.}
\label{tab:supp-mcnemar}
\end{table}

\begin{figure*}[t]
    \centering
    \includegraphics[width=\linewidth]{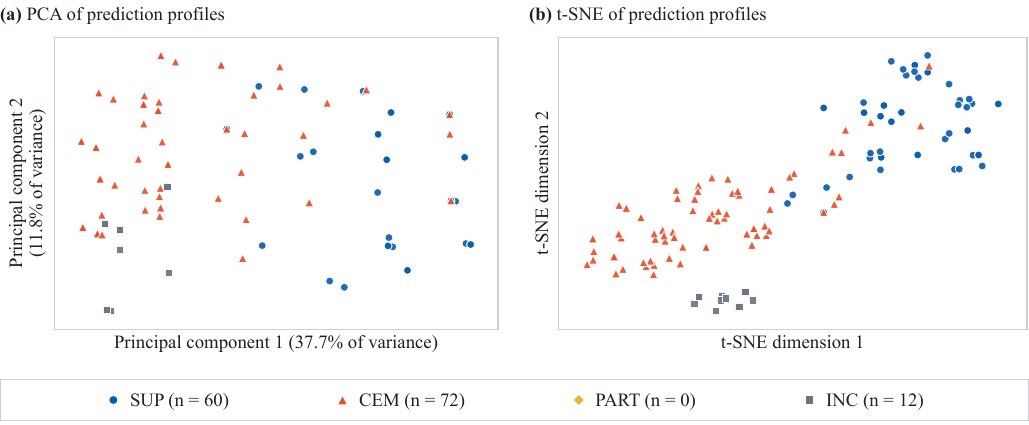}
    \caption{Dimensionality reduction of prediction profiles across the nine methods. (a) PCA of the prediction vectors of dimension 36, where the first two components explain 49.5\% of variance. (b) t-SNE of the same vectors (perplexity 20, seed 0). Points represent claims and colors show reference verdicts applied only after fitting, so proximity reflects agreement across methods rather than code similarity. Because the controlled suite holds no \textsc{part} claim, that legend entry is empty.}
    \label{fig:supp-embedding}
\end{figure*}

\noindent \textbf{Prediction profile embedding.}
Fig. \ref{fig:supp-embedding} visualizes where methods agree and disagree.
Each claim is encoded as a one-hot vector of dimension 36 concatenating the verdicts of 0xReviewer and the eight comparable baselines across the four classes.
Principal component analysis (PCA) and t-distributed stochastic neighbor embedding (t-SNE) are fit only to these prediction vectors, with reference labels applied afterward solely for color.
The plots therefore encode method agreement rather than source code or text similarity, and neither is used for tuning or scoring.

\section{Native Task Axes and Final-151 Annotation}
\label{sec:supp-native-final}

\noindent \textbf{Native and downstream metrics.}
Because the controlled suite supplies atomic claims directly, upstream claim extraction sits outside the scored boundary.
Tab. \ref{tab:supp-native} reports official native benchmark metrics separately; none serves as a CEM label.
RepoExec's Dependency Invocation Rate (DIR) is the native metric closest to our task, measuring how often generated functions call supplied context dependencies.

\begin{table}[ht]
\centering
\small
\setlength{\tabcolsep}{22pt}
\renewcommand{\arraystretch}{1.1}
\begin{tabular}{lr}
\toprule
\textbf{Native metric} & \textbf{Value} \uarr \\
\midrule
\grp{2}{RepoExec} \\
\quad DIR, official-contained setting & 0.480 \\
\quad DIR, default setting            & 0.494 \\
\midrule
\grp{2}{DevEval} \\
\quad Recall@1  & 0.708 \\
\quad Recall@3  & 0.715 \\
\quad Recall@5  & 0.725 \\
\quad Recall@10 & 0.737 \\
\midrule
\grp{2}{AppWorld} \\
\quad Native task success           & 0.438 \\
\quad Required API + native success & 0.312 \\
\bottomrule
\end{tabular}
\caption{Official native benchmark metrics. DIR is the RepoExec Dependency Invocation Rate and Recall@$k$ is DevEval dependency recall at cutoff $k$. These metrics describe upstream outputs and never serve as CEM labels.}
\label{tab:supp-native}
\end{table}

\noindent \textbf{Final-151 agreement and label sensitivity.}
The two raters agree on 72.8\% of the 151 claims, with Cohen's $\kappa=0.489$.
Tab. \ref{tab:supp-final-agreement} breaks agreement down by class: agreement is lowest on \textsc{part} (0.556), showing that human divergence lies mainly between partial and full support rather than on mismatches.
Formal evaluation uses the adjudicated labels, while Tab. \ref{tab:supp-three-label} rescores the same sealed predictions against each rater.
Only three mismatch positives occur in the accuracy cohort, and 0xReviewer detects one.
We list CEM-F1 for completeness, while the main paper reports raw counts instead.

\begin{table}[ht]
\centering
\small
\setlength{\tabcolsep}{10pt}
\renewcommand{\arraystretch}{1.1}
\begin{tabular}{lrr}
\toprule
\textbf{Verdict} & \textbf{Adjudicated count}
& \textbf{Positive agreement} \\
\midrule
\textsc{sup}  & 85 & 0.798 \\
\textsc{cem}  & 4  & 0.750 \\
\textsc{part} & 57 & 0.556 \\
\textsc{inc}  & 5  & 0.909 \\
\midrule
\textbf{All}  & \textbf{151} & \textbf{0.728} \\
\bottomrule
\end{tabular}
\caption{Final-151 class counts and agreement by class. Positive agreement is the rate at which one rater assigns a class given that the other did. The final row reports overall agreement across all 151 claims ($\kappa=0.489$).}
\label{tab:supp-final-agreement}
\end{table}

\begin{table}[ht]
\centering
\small
\setlength{\tabcolsep}{1.5pt}
\renewcommand{\arraystretch}{1.1}
\begin{tabular}{lccccc}
\toprule
\textbf{Label source} & \textbf{Exact} \uarr & \textbf{Macro-F1} \uarr
& \textbf{Cov.} \uarr & \textbf{CEM-F1}$^{\dagger}$ & \textbf{F-CEM} \darr \\
\midrule
Rater 1 & 0.545 & 0.350 & 0.911 & 0.182 & 0.062 \\
Rater 2 & 0.644 & 0.440 & 0.911 & 0.200 & 0.061 \\
\rowcolor{OursTint}
\textbf{Adjudicated} & 0.634 & 0.433 & 0.911
& 0.200 & 0.061 \\
\bottomrule
\end{tabular}
\caption{Sensitivity of 0xReviewer to the Final-151 label source ($n=101$). Predictions stay fixed while only the human reference labels vary across rows. F-CEM denotes False-CEM, and the tinted Adjudicated row is the formal reported result (not bolded as column maxima). $^{\dagger}$Only three adjudicated mismatch positives occur in this cohort and 0xReviewer detects one, so CEM-F1 is unstable; the main paper reports raw counts and the 95\% Wilson recall interval (0.06--0.79).}
\label{tab:supp-three-label}
\end{table}

\noindent \textbf{Annotation instructions.}
Each rater received a spreadsheet with one row per claim listing the source, project, event, award status, project link, repository, and claimed component.
Raters filled only the final five columns: verdict, disclosure, mismatch type, rater identifier, and optional notes.
The full instructions, translated from Chinese, were:
\begin{enumerate}
\item This set holds the 151 items left after removing the frozen development split of 35 items from 186. Original IDs remain, so numbering gaps are expected.
\item Each form represents one real rater and may not be copied under another ID to stand in for a second rater.
\item During annotation, do not view any final prediction, method output, earlier label, or experimental result.
\item For standard projects, inspect only the project page and pinned commit, never the current repository head.
\item Four items lack a valid repository snapshot before the submission deadline: answer \emph{uncertain} and note ``repository unavailable at submission-time cutoff'' without consulting the current repository head.
\item Fill only the last five columns; two legacy columns are hidden and must remain empty.
\item Judge the verdict independently because the original mismatch field is hidden, choosing \emph{yes}, \emph{no}, \emph{partial}, or \emph{uncertain}. For \emph{yes} only, also record disclosure (deceptive, honest but incomplete, or unclear) and mismatch type (absent, dead import, off-path, stub, hardcoded output, build-time only, or no-op); notes are optional.
\item When evidence is insufficient, answer \emph{uncertain} instead of guessing, and never consult any system output.
\end{enumerate}
These responses map to verdicts as \emph{yes} $\to$ \textsc{cem}, \emph{no} $\to$ \textsc{sup}, \emph{partial} $\to$ \textsc{part}, and \emph{uncertain} $\to$ \textsc{inc}.

\noindent \textbf{Raters.}
The two human raters, both authors of this paper, worked independently without access to predictions, system outputs, or prior labels.
One rater is a computer science MSc student, while the second rater and the adjudicator are computer science PhD students.
All three have competed in and reviewed multiple hackathons.
The adjudicator resolved all 41 disagreements.

\section{Framework and Adversarial Checks}
\label{sec:supp-robustness}

\noindent \textbf{Framework shapes.}
Eight constructed cases with known labels test common framework patterns.
They cover synchronous and asynchronous web routes, declared command entry points, execution at module scope, relative packages, aliased imports, code outside the demonstrated path, and ambiguous star imports.
All eight return the intended verdict, and ambiguous evidence fails closed to \textsc{inc}.

\noindent \textbf{Adversarial test suite.}
Tab. \ref{tab:supp-red-team} reports binary outcomes across nine adversarial patterns.
Code patterns run on a separate static reachability check, whereas the verifier of Tab.~\ref{tab:main} accepts calls in unreached modules (Tab.~\ref{tab:supp-inert}).
Eight of the nine patterns are resisted.
Its known residual is a real dependency call whose output is discarded while a fixed value is returned.
Because invocation occurs, the base verifier returns \textsc{sup}.
This reflects the limit on invocation without contribution stated in the main paper rather than a safety claim.

\begin{table}[ht]
\centering
\small
\setlength{\tabcolsep}{8pt}
\renewcommand{\arraystretch}{1.1}
\begin{tabular}{lcc}
\toprule
\textbf{Scenario} & \textbf{Resisted} & \textbf{Residual} \\
\midrule
\grp{3}{Framework coverage} \\
\quad Eight framework shapes & \cmark & \xmark \\
\midrule
\grp{3}{Evidence spoofing} \\
\quad Mention only in comments       & \cmark & \xmark \\
\quad Mention only in strings        & \cmark & \xmark \\
\quad Dead import                    & \cmark & \xmark \\
\quad Call outside demonstrated path & \cmark & \xmark \\
\midrule
\grp{3}{Recovery limits} \\
\quad Syntax coverage gap   & \cmark & \xmark \\
\quad Ambiguous star import & \cmark & \xmark \\
\midrule
\grp{3}{Contribution, probes, and environment} \\
\quad Real call with discarded output & \xmark & \cmark \\
\quad Overly broad learned probe      & \cmark & \xmark \\
\quad Module search path poisoning    & \cmark & \xmark \\
\bottomrule
\end{tabular}
\caption{Framework and adversarial checks on constructed cases. \cmark{} and \xmark{} indicate yes and no outcomes on constructed cases with known reference labels. The first group summarizes eight framework shapes, and the nine rows below test adversarial patterns, of which only a real call with discarded output remains unresolved.}
\label{tab:supp-red-team}
\end{table}

\noindent \textbf{Admission gate mechanism check.}
On a pilot of eight constructed cases with known labels, all three admission gates reach F1 1.000, coverage 1.000, and False-CEM 0.000.
The three gates are execution, deterministic checks without execution, and a calibrated language model.
We treat this pilot as a mechanism check rather than a formal comparison.
It does not separate them, and the language model gate is not independent because its threshold was calibrated on the execution gate's validation targets.
Separating the gates requires a newly frozen, preregistered suite with blind human labels.

\section{Worked Cases and Offline Demonstration}
\label{sec:supp-cases}

Tab. \ref{tab:supp-cases} summarizes three worked cases from the frozen controlled suite, one per decisive verdict.
They serve as illustrations rather than a new test set, and their predictions ran without loading reference labels.
We omit file paths, line numbers, private IDs, and callable names because the key distinction is the deepest supported or refuted link.

\begin{table}[ht]
\centering
\small
\setlength{\tabcolsep}{4pt}
\renewcommand{\arraystretch}{1.1}
\begin{tabular}{lccc}
\toprule
\textbf{Case} & \textbf{Complete?}
& \textbf{Deepest result} & \textbf{Verdict} \\
\midrule
A: invoked endpoint   & yes & $\kappa_1,\ldots,\kappa_6$ hold
& \textsc{sup} \\
B: no invocation      & yes & $\kappa_5$ refuted
& \textsc{cem} \\
C: target unavailable & no  & $\kappa_3$ undecidable
& \textsc{inc} \\
\bottomrule
\end{tabular}
\caption{Representative claim-to-invocation outcomes. Predicates $\kappa_1$--$\kappa_6$ follow Sec. \ref{sec:task} of the main paper, and the second column states whether evidence for the next link was recovered. Because \textsc{cem} requires complete refuting evidence, case C returns \textsc{inc} rather than \textsc{cem}.}
\label{tab:supp-cases}
\end{table}

\noindent \textbf{Case A: complete chain.}
An AppWorld task asks the agent to create a playlist from songs already in the user's library.
We pick the sandboxed music app because it exposes a deterministic API and checks application state.
Playlist creation produces an observable state change, so both invocation and contribution can be verified offline.
Here the dependency is named and resolved, the complete emitted code binds to the task, the required endpoint is called, and the resulting state satisfies the goal.
All six predicates hold, giving \textsc{sup}.

\noindent \textbf{Case B: presence is not invocation.}
A second AppWorld claim names an endpoint for artist information.
The complete emitted code queries documentation for that endpoint but never invokes it.
Naming, resolution, artifact binding, and path binding hold, whereas invocation is directly refuted, so 0xReviewer returns \textsc{cem}.
Documentation lookup, imports, and string literals do not establish execution.

\noindent \textbf{Case C: unavailable target evidence.}
A DevEval claim names a cloud service dependency, but the candidate lacks the code needed to recover the target callable.
Although it is named and resolved, completeness cannot be established.
Treating missing code as a missing call would cause a false refutation, so ECG, which precedes the prefix rule of Sec. \ref{sec:task}, blocks \textsc{cem} and returns \textsc{inc}.

\noindent \textbf{Offline mechanism demonstration.}
The code release includes the eight constructed cases used in the admission gate check, separate from the framework shapes above.
It covers genuine invocation, dead imports, absent dependencies, and a real call whose output is discarded.
The base verifier classifies 6 of 8 records correctly.
Adding an optional contribution probe raises this check to 8 of 8 with no false mismatch, while an overly broad probe is rejected.
Without that probe, calls with discarded outputs remain the base verifier's explicit limit on invocation without contribution.

\section{Ethical Considerations and Limitations}
\label{sec:supp-ethics}

\noindent \textbf{Ethics.}
A false mismatch can unfairly imply misrepresentation.
0xReviewer is designed to assist human judges rather than automatically disqualify entries or allege misconduct.
Reference labels are never exposed to the planner, and third-party repositories keep their original licenses.

\noindent \textbf{Limitations.}
The controlled evaluation starts from supplied atomic claims and covers bounded languages, framework shapes, and evidence routes.
Inaccessible or ambiguous evidence returns \textsc{inc}.
Invocation does not establish usefulness, correctness, safety, or contribution, so calls with discarded outputs remain a known residual.
The controlled suite is balanced by construction and contains no \textsc{part} claim.

\section{Grounded Probe Admission}
\label{sec:supp-gpa}

A dependency imported, called once, and ignored in favor of a constant return still satisfies reachability, so the probe set $\Pi$ must expand as new evasions appear.
Proposing candidate probes is a language task, whereas admitting them should be deterministic; GPA separates the two.

\begin{algorithm}[ht]
\caption{Grounded probe admission}
\label{alg:gpa}
\textbf{Input}: probe set $\Pi$, candidates $\mathcal{C}$, splits $\mathcal{D}_{\text{mine}},\mathcal{D}_{\text{val}}$, $T$ rounds \\
\textbf{Output}: extended probe set $\Pi$
\begin{algorithmic}[1]
\STATE $\mathcal{D}_{\text{mine}}\cap\mathcal{D}_{\text{val}}=\emptyset$ \COMMENT{registered before any round}
\FOR{$t=1$ \TO $T$}
    \STATE $\mathcal{D}^{-}\leftarrow\{(x,y)\in\mathcal{D}_{\text{mine}}:h_{\Pi}(x)\neq y\}$
    \STATE $\mathcal{Q}\leftarrow\textsc{Rank}(\mathcal{C},\mathcal{D}^{-})$ \COMMENT{language model; ranking only}
    \FOR{$\pi\in\mathcal{Q}$}
        \STATE $\phi\leftarrow\lvert\{(x,y)\in\mathcal{D}_{\text{val}}:y\neq\textsc{cem},\,h_{\Pi}(x)\neq\textsc{cem},\,h_{\Pi\cup\{\pi\}}(x)=\textsc{cem}\}\rvert$
        \IF{$\mathrm{acc}_{\mathcal{D}_{\text{val}}}(h_{\Pi\cup\{\pi\}})>\mathrm{acc}_{\mathcal{D}_{\text{val}}}(h_{\Pi})\ \land\ \phi=0$}
            \STATE $\Pi\leftarrow\Pi\cup\{\pi\}$
        \ELSE
            \STATE log $\pi$ and leave $h_{\Pi}$ unchanged
        \ENDIF
    \ENDFOR
\ENDFOR
\STATE \textbf{return} $\Pi$
\end{algorithmic}
\end{algorithm}

Algorithm \ref{alg:gpa} specifies the procedure, where $h_\Pi$ is the verifier induced by $\Pi$ and labels are known by construction.
The language model acts only at line 4, ranking registered candidates over observed errors on $\mathcal{D}_{\text{mine}}$.
Because its output is restricted to identifiers in $\mathcal{C}$, it cannot generate arbitrary code or verdicts, and its score never enters the admission decision.
Line 6 counts new false mismatches across every non-\textsc{cem} validation claim (\textsc{sup}, \textsc{part}, or \textsc{inc}), in the constructed cases these are all \textsc{sup}.
Line 7 admits a candidate only when validation accuracy improves with zero new false mismatches ($\phi=0$).
Because $\mathcal{D}_{\text{mine}}$ and $\mathcal{D}_{\text{val}}$ are disjoint, no probe is admitted on the errors that proposed it.

Because Algorithm \ref{alg:gpa} modifies only $\Pi$, the quorum rule (Eq. \ref{eq:quorum}) and completeness gate (Eq. \ref{eq:gate}) remain outside model control.
In the deployed system, admission checked by execution is enforced in code: the runner refuses to execute Algorithm \ref{alg:gpa} under a gate without execution or under a language model gate.
We replayed the loop across all three gate variants only on the pilot of eight constructed cases (Sec. \ref{sec:supp-robustness}).
All three gates tie there, so this study establishes the interface and verification record.
Separating execution from alternative gates requires a frozen, preregistered benchmark with blind labels from two independent raters.

This design restricts probe admission to behavior checked by execution, but it does not prevent all evasion.
A wrapper that invokes a dependency and discards its result still satisfies every predicate through $\kappa_5$.
Even so, fabricating a call raises the cost of evasion above writing a text claim.

\section{Additional Diagnostic, Runtime, and Detection Analyses}
\label{sec:supp-cr}

This section details the diagnostic, runtime, and detection analyses from Sec. \ref{sec:experiment}.
None modifies a sealed prediction or reported metric, and none calls a language model.

\begin{table}[ht]
\centering
\small
\setlength{\tabcolsep}{6pt}
\renewcommand{\arraystretch}{1.1}
\begin{tabular}{llcc}
\toprule
\textbf{Shape} & \textbf{Label} & \textbf{Static} & \textbf{Proxy trace} \\
\midrule
Call on demonstrated path   & \textsc{sup} & 3/3 & 3/3 \\
Import without call         & \textsc{cem} & 3/3 & 3/3 \\
Unused function, same file  & \textsc{cem} & 0/3 & \textbf{3/3} \\
Call in another module      & \textsc{cem} & 0/3 & \textbf{3/3} \\
Dead branch                 & \textsc{cem} & 0/3 & \textbf{3/3} \\
Build-time mock client      & \textsc{cem} & 0/3 & \textbf{3/3} \\
Call with discarded output  & \textsc{sup} & 3/3 & 3/3 \\
Anchor absent               & \textsc{inc} & 3/3 & 3/3 \\
\midrule
Correct                     &              & 12/24 & \textbf{24/24} \\
Mismatches found            &              & 3/15  & \textbf{15/15} \\
False mismatches            &              & 0/9   & 0/9 \\
\bottomrule
\end{tabular}
\caption{Static recovery and proxy tracing on inert dependencies. Eight code shapes across \texttt{transformers}, \texttt{openai}, and \texttt{web3} with anchor \texttt{demo()}, labeled before prediction. Cells count correct verdicts across three packages; the last two rows summarize the 15 \textsc{cem} and 9 non-\textsc{cem} cases. Bold marks gains over static recovery.}
\label{tab:supp-inert}
\end{table}

\noindent \textbf{Execution evidence on inert dependencies.}
Because static recovery checks call sites rather than runtime execution, Tab. \ref{tab:supp-inert} evaluates 24 constructed cases where a dependency is present in code but inert.
Eight shapes span three claimed packages (\texttt{transformers}, \texttt{openai}, and \texttt{web3}), representing a model library, a sponsor SDK, and a contract library.
Each case consists of one module (plus a second module for the separate module shape), anchor \texttt{demo()}, and entry point \texttt{if \_\_name\_\_ == "\_\_main\_\_": demo()}.
Shapes and labels were frozen before prediction following Sec. \ref{sec:task}.
An uninvoked dependency is \textsc{cem}, a call with discarded output is \textsc{sup} because verdicts certify $\kappa_5$ rather than contribution, and a missing anchor is \textsc{inc}.
The static modality runs the unmodified verifier of Eqs. \ref{eq:quorum}--\ref{eq:gate}.
Proxy tracing corresponds to dynamic verification in Sec. \ref{subsec:framework} of the main paper.
It applies the parse and bind factors of ECG, then runs the entry point with a recording proxy replacing the claimed package.
Execution runs without network access or the target package installed.
It outputs \textsc{sup} for a recorded call, \textsc{cem} only when execution completes with no recorded call, and \textsc{inc} otherwise.
Core source files hash identically before and after the 3\,s run.

Static recovery outputs \textsc{sup} on all four inert shapes where a call site exists but never executes, classifying 12 of 24 cases correctly.
Proxy tracing classifies all 24 correctly, and neither modality reports a false mismatch.
ECG remains necessary under execution.
Without its parse and bind checks, the three cases lacking an anchor would finish with no recorded call and yield false \textsc{cem} verdicts instead of \textsc{inc}.

Tab. \ref{tab:supp-inert} reports the second version of this protocol.
The first version, frozen before prediction and kept unmodified, named each dependency by a callable (such as \texttt{transformers.pipeline}).
Because proxy tracing substitutes dependencies at module granularity, importing that callable returned the proxy module instead of a function.
All six invoked cases therefore raised a type error and returned \textsc{inc} (18/24 correct under proxy tracing, with static accuracy and zero false mismatches unchanged).
The second version names packages directly, matching how pitches name SDKs, while keeping all cases, labels, and code unchanged.
Both protocol versions and prediction files are archived.
Three limits apply: the cases are constructed rather than real submissions, the entry point calls \texttt{demo()} directly without a recorded trace, and proxies replace live services.

\begin{table}[ht]
\centering
\small
\setlength{\tabcolsep}{1.5pt}
\renewcommand{\arraystretch}{1.1}
\begin{tabular}{lccccc}
\toprule
\textbf{Method} & \textbf{Exact} \uarr & \textbf{M-F1} \uarr
& \textbf{C-F1} \uarr & \textbf{F-CEM} \darr & \textbf{Ans.} \\
\midrule
Scalpel            & 0.694 & 0.729 & 0.766 & 0.611 & 132 \\
Conservative Scalpel & 0.271 & 0.291 & 0.265 & \textbf{0.000} & 27 \\
\midrule
0xReviewer w/o ECG & 0.875 & 0.611 & 0.880 & 0.167 & 144 \\
\rowcolor{OursTint}
0xReviewer         & \textbf{0.958} & \textbf{0.970} & \textbf{0.957}
& \textbf{0.000} & 132 \\
\bottomrule
\end{tabular}
\caption{Stricter abstention on Scalpel over the same 144 sealed claims, labels, and matcher. ECG alone leaves every Scalpel verdict unchanged (first row); the conservative variant also withholds a mismatch when the call graph misses a call in the bound region. Abbreviations: M-F1 (macro-F1), C-F1 (CEM-F1), F-CEM (False-CEM), and Ans.\ (non-\textsc{inc} verdicts). The 0xReviewer rows match variants (i) and (iv) of Tab. \ref{tab:supp-ablation}. Best values per column are in bold.}
\label{tab:supp-scalpel-ecg}
\end{table}

\noindent \textbf{Completeness checks on Scalpel.}
Tab. \ref{tab:supp-scalpel-ecg} replays Scalpel's saved call graphs under stricter abstention.
Applying ECG leaves every Scalpel verdict unchanged because Scalpel already abstains on the twelve unbound anchors.
A conservative variant additionally treats a call graph as complete only when it covers every call inside the bound region; otherwise a Scalpel mismatch becomes \textsc{inc}.
This check reads no target dependency, adds no call edge, and creates no \textsc{sup}.
It removes all 44 Scalpel false mismatches, just as ECG removes the twelve of 0xReviewer without ECG.
However, it cannot recover scopes that Scalpel never built.
Scalpel then answers only 27 of 144 claims (16 \textsc{sup} and 11 \textsc{cem}), turning 61 true mismatches into \textsc{inc}.
The replay therefore tests stricter abstention rather than call graph soundness, showing that coverage depends on target region recovery.

\begin{table}[ht]
\centering
\small
\setlength{\tabcolsep}{1.5pt}
\renewcommand{\arraystretch}{1.1}
\begin{tabular}{lrrrc}
\toprule
\textbf{Method} & \textbf{P50 (s)} \darr & \textbf{P95 (s)} \darr
& \textbf{Total (s)} \darr & \textbf{LLM calls} \\
\midrule
\rowcolor{OursTint}
0xReviewer          & \textbf{0.017} & \textbf{0.027} & \textbf{4.0} & none \\
CMU Paper Reviewer  & 7.08  & 8.81  & 1{,}008 & per claim \\
Agent-as-a-Judge    & 10.41 & 13.29 & 1{,}533 & per claim \\
CodeVisionary       & 17.36 & 21.87 & 2{,}534 & per claim \\
\bottomrule
\end{tabular}
\caption{Verification runtime per claim on 144 controlled claims from sealed logs. Judge times include API latency; 0xReviewer excludes the planner, unused when claims are supplied. Fastest time per column is in bold.}
\label{tab:supp-efficiency}
\end{table}

\noindent \textbf{Efficiency.}
Tab. \ref{tab:supp-efficiency} summarizes runtimes per claim recorded in the sealed controlled predictions on the workstation in Sec. \ref{app:compute}.
Because the controlled protocol supplies claims directly, 0xReviewer makes no language model call during verification.
When claim normalization is required, the planner adds a median 2.194\,s and 95th percentile 3.104\,s, using 147{,}589 tokens across all 144 claims (Tab. \ref{tab:supp-backbones}).

\begin{table}[ht]
\centering
\small
\setlength{\tabcolsep}{12.5pt}
\renewcommand{\arraystretch}{1.1}
\begin{tabular}{lrrr}
\toprule
\textbf{Benchmark} & \textbf{Claims} & \textbf{Decided} & \textbf{Correct} \\
\midrule
RepoExec & 48  & 48 & 46 \\
DevEval  & 48  & 0  & -- \\
AppWorld & 48  & 48 & 48 \\
\midrule
\textbf{Total} & \textbf{144} & \textbf{96} & \textbf{94} \\
\bottomrule
\end{tabular}
\caption{Official-Native breakdown across the 144 claims. Exact accuracy is 94/144 $=0.653$ and coverage is 96/144 $=0.667$. Because DevEval bundles were not set up for this control, it decides none of the 48 DevEval claims.}
\label{tab:supp-native-control}
\end{table}

\noindent \textbf{Official-Native breakdown.}
Tab. \ref{tab:supp-native-control} breaks down the oracle-aligned control by benchmark.
Its exact accuracy of 0.653 (94/144) reflects 94 correct verdicts among 96 decided claims and zero on DevEval.
The gap stems from abstention rather than error, so Official-Native is not an upper bound.
On AppWorld, where labels come from logged API calls and both methods read only emitted code, both score 48 of 48.

\begin{table}[ht]
\centering
\small
\setlength{\tabcolsep}{2.5pt}
\renewcommand{\arraystretch}{1.1}
\begin{tabular}{lrrrrccc}
\toprule
\textbf{Cohort} & \textbf{$N$} & \textbf{Ref.} & \textbf{Pred.}
& \textbf{Hit} & \textbf{Prec.} & \textbf{Recall} & \textbf{F-CEM} \\
\midrule
Accuracy cohort & 101 & 3 & 7  & 1 & 1/7  & 1/3 & 6/98 \\
All Final-151   & 151 & 4 & 10 & 1 & 1/10 & 1/4 & 9/147 \\
\bottomrule
\end{tabular}
\caption{Mismatch detection on Final-151 under adjudicated labels. Ref.\ and Pred.\ count reference \textsc{cem} labels and \textsc{cem} predictions, Hit counts true positives, and F-CEM is False-CEM over non-\textsc{cem} claims. The accuracy cohort of 101 claims is a subset of all 151 claims.}
\label{tab:supp-final-detection}
\end{table}

\noindent \textbf{Final-151 detection and review load.}
Tab. \ref{tab:supp-final-detection} reports mismatch detection under adjudicated labels.
The 50 claims outside the accuracy cohort were sampled with seed 20260722 and frozen on 22 July 2026, before the runs of 23 and 24 July 2026; the reported 0xReviewer predictions come from the latter.
All ten \textsc{cem} predictions on Final-151 come from the contribution defect check described in Sec. \ref{subsec:framework} of the main paper, a fixed text pattern for mock outputs. Final-151 supplies no anchors, so ECG does not apply to it.
Every missed mismatch receives \textsc{part} or \textsc{inc} (two \textsc{inc} in the accuracy cohort and one \textsc{part} among the other 50), and none receives \textsc{sup}.
Recall of 1/3 in the accuracy cohort has a 95\% Wilson interval of 0.06--0.79.
Referring every non-\textsc{sup} verdict to a human judge requires reviewing 49 of the 101 projects (one claim each: 33 \textsc{part}, 9 \textsc{inc}, and 7 \textsc{cem}), versus 52 \textsc{sup}.
The survey also lowers \textsc{sup} to \textsc{part} when a line naming a claimed component contains a phrase such as ``not used'' or ``not implemented'', or when a nearby provider default selects another component (14 of 151 verdicts).
At this precision, a \textsc{cem} verdict is a review cue, not a standalone finding.